\pdfoutput=1

\documentclass[letterpaper, 10 pt, conference]{ieeeconf}

\IEEEoverridecommandlockouts
\usepackage[T1]{fontenc}
\usepackage{amsmath}
\usepackage{amssymb}
\usepackage{graphicx}
\usepackage{stfloats}
\usepackage[dvipsnames]{xcolor}
\usepackage{url}
\usepackage{cite}

\makeatletter
\g@addto@macro\normalsize{%
  \setlength\abovedisplayskip{10pt plus 2pt minus 2pt}%
  \setlength\belowdisplayskip{10pt plus 2pt minus 2pt}%
  \setlength\abovedisplayshortskip{7pt plus 2pt minus 1pt}%
  \setlength\belowdisplayshortskip{7pt plus 2pt minus 1pt}%
}
\makeatother
\IfFileExists{cmex8.pfb}{}{\DeclareFontShape{OMX}{cmex}{m}{n}{<-7.5>cmex7 <7.5->cmex10}{}}
\IfFileExists{cmbx6.pfb}{}{\DeclareFontShape{OT1}{cmr}{bx}{n}{<-7.5>cmbx7 <7.5->cmbx10}{}}

\newcommand{\method}{LuBan}

\title{\LARGE \bf
\method: Learned-Dynamics Unrolled Backpropagation with\\
Adversarial Natural-Gait Priors for Quadruped Locomotion
}
\author{Leihong Xu$^{1}$, Kun Zhang$^{1}$, Zhaoyang Cai$^{1,*}$, and Lei Zhang$^{1}$%
\thanks{This work was supported by the Beijing Natural Science Foundation (L2608157).}%
\thanks{$^{1}$Leihong Xu, Kun Zhang, Zhaoyang Cai, and Lei Zhang are with the School of Intelligent Science and Technology, Beijing University of Civil Engineering and Architecture, Beijing, China.}%
\thanks{$^{*}$Corresponding author: {\tt\small caizhaoyang@bucea.edu.cn}}%
}

\makeatletter
\IEEEaftertitletext{%
  \begin{minipage}{\textwidth}%
    \centering
    \setlength{\abovecaptionskip}{4pt}%
    \includegraphics[width=\textwidth]{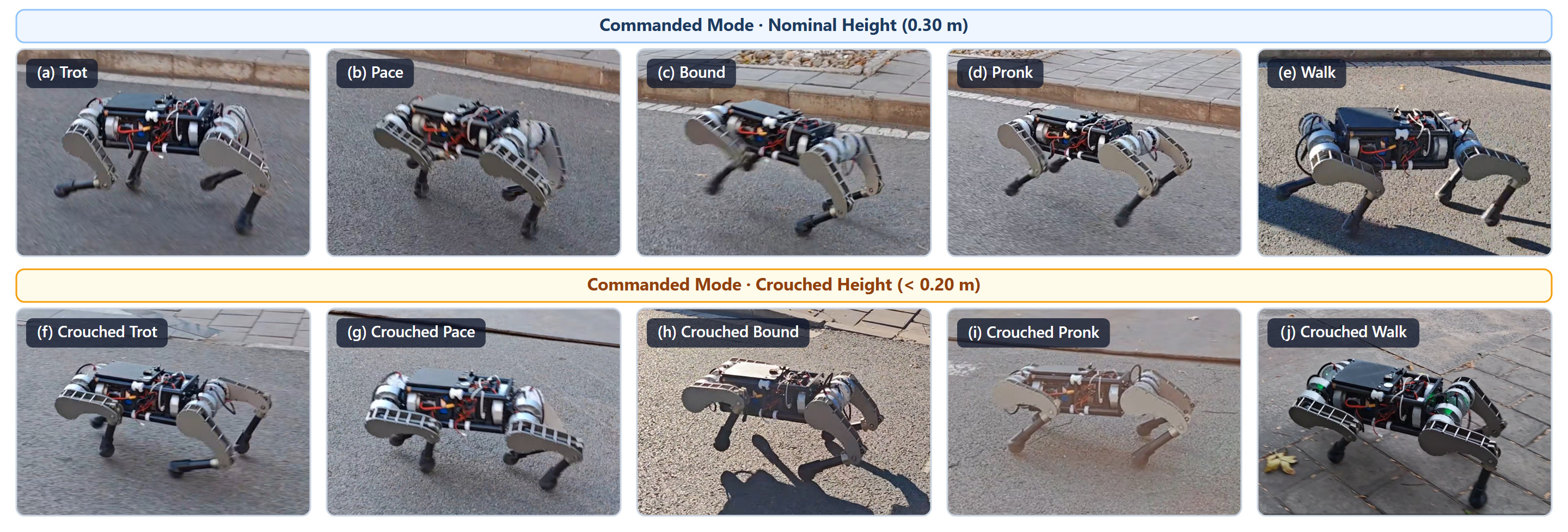}%
    \def\@captype{figure}%
    \caption{Outdoor deployment of \method{} on Qua, a low-cost quadruped that we designed and built. Top row (a)--(e): all five commanded gaits at the nominal $0.30\text{ m}$ height. Bottom row (f)--(j): crouched execution below $0.20\text{ m}$ across all five gaits, confirming posture decoupling from nominal-height demonstrations.}%
    \label{fig:teaser}%
  \end{minipage}%
  \vspace{10pt}%
}
\makeatother

\begin{document}

\maketitle
\thispagestyle{empty}
\pagestyle{empty}

\begin{abstract}
Quadruped robots adjust stride, frequency, and posture across speeds, heights,
and terrains while preserving natural gaits, yet sparse demonstrations cover
only fixed speeds and nominal heights on flat ground. Model-free reinforcement
learning discovers initial multi-gait behaviors, but high-variance returns
limit foot-impact, symmetry, and crouch refinement. Reference-tracking
backpropagation through time (BPTT) follows time-aligned trajectories that
penalize stride and height extrapolation. We present \method{}, a world-model
BPTT framework that refines a multi-gait policy initialized from proximal
policy optimization via short imagined rollouts in a learned residual world
model. To resolve vanishing, conflicting, and discontinuous first-order
gradients in contact-rich adversarial BPTT, we introduce continuous gradient
conditioning (CGC), unifying an unclipped, height-modulated style prior and
inverse-kinematics height resets with differentiable landing, smooth
link-collision, and straight-through terrain gradients. Combined with soft
survival weighting and commanded--adaptive latent alignment, \method{}
transfers zero-shot to our low-cost quadruped Qua.
\end{abstract}

\section{INTRODUCTION}

Quadrupedal animals switch among walking, trotting, pacing, and bounding. They
adjust stride length, step frequency, and body height across speeds and terrains.
A single robot controller needs to generalize beyond demonstrations at a few straight-line
speeds and a nominal height~\cite{dicarlo2018mpc,winkler2018towr,hwangbo2019agile}.

Model predictive control and trajectory optimization produce dynamic gaits,
yet reliance on accurate dynamics and pre-specified contact schedules limits terrain
adaptation~\cite{dicarlo2018mpc,winkler2018towr}. Reinforcement learning
enables robust proprioceptive~\cite{hwangbo2019agile,lee2020learning,
ji2022concurrent,nahrendra2023dreamwaq,rudin2022leggedgym} and
perceptive~\cite{miki2022perceptive} rough-terrain locomotion. Proximal policy
optimization (PPO)~\cite{schulman2017ppo} discovers coarse gaits using gait
parameters, action priors, or adversarial motion priors~\cite{margolis2022walk,
escontrela2022amp,liu2025skill,bellegarda2025allgaits,sood2026apex}. Its noisy
scalar returns limit refinement of foot impacts, gait symmetry, and crouched
postures across commands.

\begin{figure*}[!b]
  \centering
  \setlength{\abovecaptionskip}{4pt}
  \includegraphics[width=\textwidth]{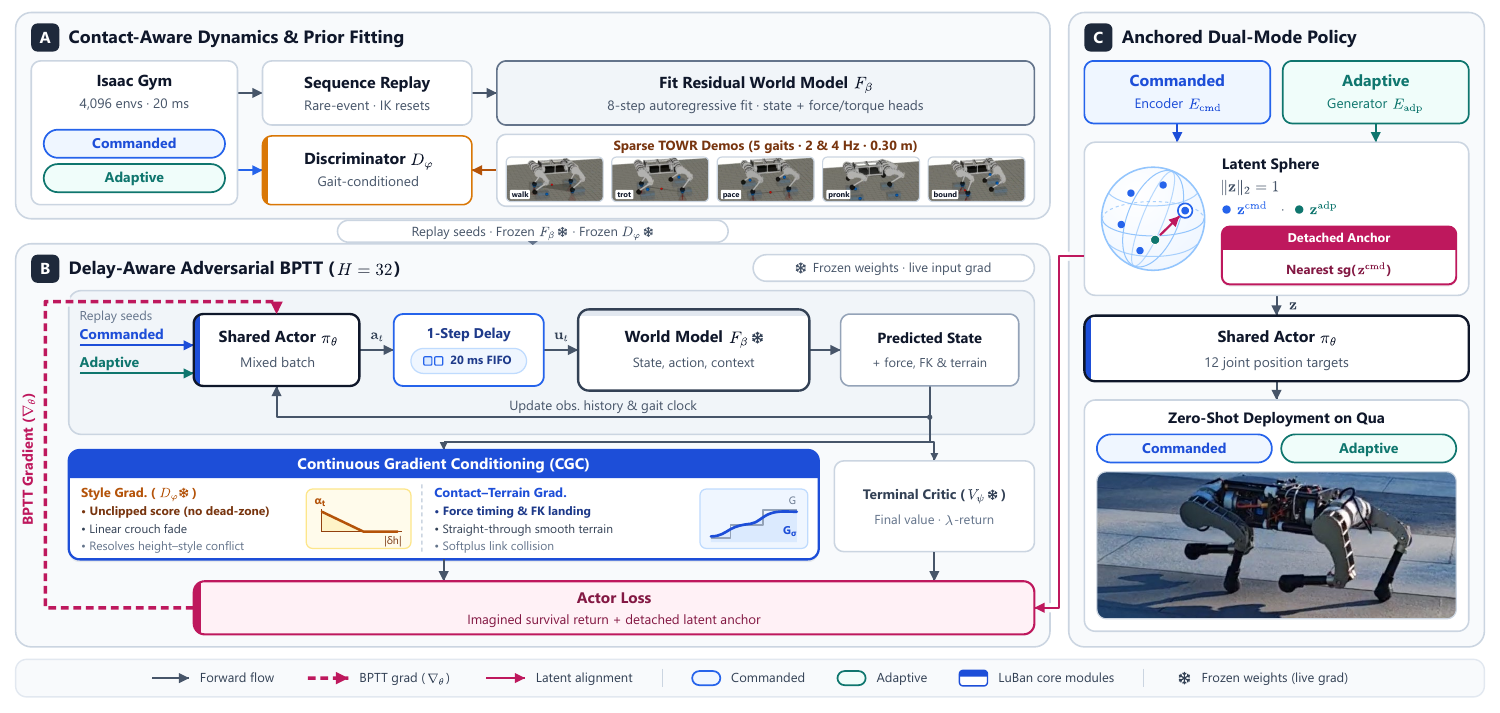}
  \caption{Overview of \method{}.
  (A) Contact-aware rollouts with rare-event replay and IK resets fit the
  residual world model and gait-conditioned discriminator.
  (B) Adversarial BPTT over 32 imagined steps updates the shared
  actor via continuous gradient conditioning, uniting the style and
  contact--terrain gradient branches alongside the terminal critic and detached
  latent anchor.
  (C) Anchored commanded and adaptive latents condition the shared actor for
  deployment on Qua.}
  \label{fig:method}
\end{figure*}

Differentiable simulation and learned world models provide low-variance
gradients via backpropagation through time (BPTT)~\cite{hafner2020dreamer,
xu2022shac,song2024diffsim,liao2026supermimic}. SuperMimic unrolls a learned
model for humanoid tracking~\cite{liao2026supermimic}. Time-aligned tracking
can penalize stride and height changes beyond demonstrations.
Directly applying adversarial priors in contact-rich BPTT introduces three
first-order gradient pathologies: zero-clipped style rewards and discrete
terrain grids cause gradient vanishing, nominal-height demonstrations
create height--style gradient conflict during crouching, and non-smooth
foot impacts and discrete collisions disrupt multi-step gradients.

To address these challenges, we present \method{}, a world-model BPTT
framework that refines a PPO-initialized multi-gait controller beyond
sparse demonstrations. Through imagined rollouts in a learned residual world model, \method{}
introduces continuous gradient conditioning (CGC) alongside latent-space
anchoring for direct deployment on our quadruped Qua, as shown in Fig.~\ref{fig:teaser}.
\mbox{Our main contributions are:}
\begin{itemize}
  \item Continuous gradient conditioning unifies unclipped, height-modulated
  style with target-height resets, differentiable landing and collision, and
  straight-through terrain gradients to resolve vanishing, conflict, and
  discontinuity in adversarial world-model BPTT.
  \item Dual-mode optimization in a shared unit-norm gait latent
  space combines a residual world model, soft survival weighting, and
  detached latent anchoring.
  \item Zero-shot hardware trials on Qua cover standing, crouching, five
  commanded gaits, disturbance recovery, and adaptive rough-terrain traversal.
\end{itemize}

\section{RELATED WORK}

\subsection{Multi-Gait Locomotion}

Learning-based quadruped controllers can generate diverse gaits using explicit
gait parameters, coupled oscillators, or action priors~\cite{margolis2022walk,
bellegarda2025allgaits,sood2026apex}. However, relying solely on hand-crafted
task rewards often requires tedious tuning and can still yield unnatural or
jerky motion~\cite{escontrela2022amp}. To improve motion quality, latent skill
spaces enable continuous blending across gaits~\cite{mitchell2025gaitor}.
Reference motions further guide leg coordination, either as direct tracking
targets~\cite{peng2018deepmimic} or through adversarial motion
priors~\cite{peng2021amp,escontrela2022amp}. Combining a gait-conditioned
adversarial prior with explicit gait rewards, Liu et al.~\cite{liu2025skill}
train a shared latent controller for both commanded and adaptive gaits.
Nevertheless, these multi-gait frameworks rely on model-free PPO with
high-variance sampled returns. As a result, credit assignment remains difficult
across multiple gaits, varying base heights, and rapid contact switches.

\subsection{Differentiable Policy Learning}

Differentiable physics simulators and learned world models enable first-order
policy optimization via BPTT~\cite{hafner2020dreamer,xu2022shac,
song2024diffsim}. In character and humanoid control, reference motions guide
whole-body skills in DeepMimic, MaskedMimic, and
BeyondMimic~\cite{peng2018deepmimic,tessler2024maskedmimic,
liao2026beyondmimic}. Building on a learned world model,
SuperMimic~\cite{liao2026supermimic} trains humanoid motion trackers through
short imagined rollouts. However, enforcing time-aligned reference targets
restricts stride and posture adaptation when commanded speed, step frequency, or
height leaves the sparse demonstrations. Other studies backpropagate
adversarial rewards through learned dynamics~\cite{baram2017mgail} or smooth
stiff contact gradients in differentiable simulators~\cite{aditya2026bcg}. Yet clipped style rewards lose
gradients at low discriminator scores, while discrete collisions and hard
terminations can disrupt multi-step gradient flow.
In contrast, \method{} applies continuous gradient conditioning across both
adversarial style and contact--terrain objectives in a learned residual
world model, unifying commanded multi-gait control and adaptive locomotion.

\section{METHOD}

An overview of the proposed world-model BPTT framework, \method{}, is shown in
Fig.~\ref{fig:method}. In this section, we first present the dual-mode latent
actor and online model fitting, and then detail imagined rollouts together with
our continuous gradient conditioning method.

\subsection{Dual-Mode Latent Actor}
\label{sec:actor}

At step $t$, proprioceptive feedback forms the vector
$\mathbf{p}_t = (\mathbf{g}_t, \omega_t, \mathbf{q}_t - \mathbf{q}_{\mathrm{stand}}, \dot{\mathbf{q}}_t, \mathbf{a}_{t-1})$,
comprising projected gravity $\mathbf{g}_t$, base angular velocity
$\omega_t$, joint positions $\mathbf{q}_t$ relative to the
standing pose $\mathbf{q}_{\mathrm{stand}}$, joint velocities
$\dot{\mathbf{q}}_t$, and the previous action $\mathbf{a}_{t-1}$. A memory
encoder maps the five latest frames
$\mathbf{h}_t = (\mathbf{p}_{t-4}, \ldots, \mathbf{p}_t)$ to a history feature
$\mathbf{m}_t$, from which an estimator predicts the base linear velocity
$\hat{\mathbf{v}}_t$.

Following Liu et al.~\cite{liu2025skill}, both modes share a low-level actor
through the gait latent $\mathbf{z}_t \in \mathbb{S}^{15}$ with $\lVert\mathbf{z}_t\rVert_2 = 1$,
as in Fig.~\ref{fig:method}(C). Let $\mathbf{c}_t$ be the planar and yaw
velocity command and $\rho_t$ be the gait parameters comprising gait phase,
leg phase offsets, step frequency, stance ratio, and base-height offset $\delta h_t$.
Two $\ell_2$-normalized encoders produce $\mathbf{z}_t$:
\begin{equation}
  \mathbf{z}_t =
  \begin{cases}
    E_{\mathrm{cmd}}(\rho_t), & \text{commanded mode},\\[2pt]
    E_{\mathrm{adp}}(\mathbf{c}_t, \mathbf{p}_t), & \text{adaptive mode}.
  \end{cases}
  \label{eq:gait-latent}
\end{equation}
The shared actor then outputs joint actions $\mathbf{a}_t \in \mathbb{R}^{12}$
and PD position targets $\mathbf{q}_t^{\mathrm{des}}$:
\begin{equation}
  \begin{aligned}
    &\mathbf{a}_t = \pi_\theta\bigl(\mathbf{c}_t, \mathbf{m}_t,
      \operatorname{sg}(\hat{\mathbf{v}}_t), \mathbf{z}_t\bigr), \\
    &\mathbf{q}_t^{\mathrm{des}} = \mathbf{q}_{\mathrm{stand}}
      + \mathbf{K}_a \mathbf{a}_t,
  \end{aligned}
  \label{eq:joint-target}
\end{equation}
where $\mathbf{K}_a$ is a diagonal scaling matrix and $\operatorname{sg}(\cdot)$
denotes stop-gradient.

Without style rewards, adaptive latents can drift away from natural gaits
during BPTT. Therefore, at the start of each mixed batch, we supervise
$\hat{\mathbf{v}}_t$ against the scaled base velocity
$\mathbf{v}_t^{\mathrm{base}}$ and align each adaptive latent in set
$\mathcal{A}$ to its nearest commanded latent in set $\mathcal{C}$:
\begin{align}
  &\mathcal{L}_{\mathrm{est}} = \mathbb{E}\!\bigl[
    \lVert \hat{\mathbf{v}}_t - \mathbf{v}_t^{\mathrm{base}} \rVert_2^2
  \bigr],
  \label{eq:est-loss}\\[2pt]
  &\mathcal{L}_{\mathrm{lat}} = \frac{1}{|\mathcal{A}|}\sum_{i \in \mathcal{A}}
    \Bigl[1 - \max_{j \in \mathcal{C}}\,
      \mathbf{z}_i^{\mathrm{adp}\,\top}
      \operatorname{sg}\bigl(\mathbf{z}_j^{\mathrm{cmd}}\bigr)\Bigr].
  \label{eq:latent-loss}
\end{align}
Detaching $\mathbf{z}_j^{\mathrm{cmd}}$ keeps adaptive behaviors near feasible
gaits without altering $E_{\mathrm{cmd}}$.

\subsection{Online Model Fitting}
\label{sec:model-fitting}

In Fig.~\ref{fig:method}(A), simulator transitions continuously update the world
model and the discriminator. The residual world model $F_\beta$ receives
heading-invariant robot features $\mathbf{x}_t$, the executed action
$\mathbf{u}_t$, normalized physical parameters $\xi_t$, external
base wrench $\mathbf{d}_t$, and local terrain heights $\mathbf{T}_t$. It
outputs a frame-local state increment and auxiliary contact predictions:
\begin{equation}
  (\Delta\hat{\mathbf{x}}_t, \hat{\mathbf{y}}_{t+1})
  = F_\beta(\mathbf{x}_t, \mathbf{u}_t, \xi_t, \mathbf{d}_t, \mathbf{T}_t).
  \label{eq:world-model-step}
\end{equation}
Base orientation is updated on $SO(3)$ via exponential-map composition. The
auxiliary head $\hat{\mathbf{y}}_{t+1}$ predicts foot contact forces, last-step
motor torques, and link or base contact logits.

We fit $F_\beta$ over $K=8$-step replay windows~\cite{liao2026supermimic}.
Starting from a logged state, predicted states are fed back autoregressively
under logged actions:
\begin{equation}
  \mathcal{L}_{\mathrm{WM}}(\beta)
  = \mathbb{E}_{\mathrm{replay}}\!\left[
    \sum_{j=1}^{K} b_j
    \bigl(\ell_{\mathrm{state}}^{(j)} + \ell_{\mathrm{aux}}^{(j)}\bigr)
  \right],
  \label{eq:world-model-loss}
\end{equation}
where $b_j \in \{0,1\}$ masks steps after resets or velocity pushes,
$\ell_{\mathrm{state}}^{(j)}$ is the normalized local-frame state error, and
$\ell_{\mathrm{aux}}^{(j)}$ combines log-force and torque squared errors with
contact cross-entropy. Contact switches and flight phases are sparse in standard
rollouts. Each batch therefore mixes uniform windows with windows prioritized
for contact changes, aerial frames, falls, and wrenches, alongside a rare-event
archive.
Specifically, each $2{,}048$-window update draws $50\%$ uniform samples, $25\%$
prioritized transitions, and $25\%$ windows from a $50{,}000$-entry archive
updated with admission probability $0.02$ so rare contact dynamics turn over slowly.
To further expose $F_\beta$ to off-policy slips and recoveries during
collection, $25\%$ of environments apply temporally correlated
Ornstein--Uhlenbeck action noise with $\sigma = 0.3$ and mean reversion
$2.0\text{ s}^{-1}$, while the rest add Gaussian noise with $\sigma = 0.1$.

Meanwhile, a gait-conditioned discriminator $D_\varphi$ is trained on real
commanded transitions and sparse straight-line TOWR clips~\cite{winkler2018towr,
liu2025skill}. It scores consecutive state pairs $(\mathbf{s}_t, \mathbf{s}_{t+1})$
of joint positions, joint velocities, and base-frame velocities under a matched
gait label $\mathbf{e}_t$:
\begin{equation}
  \begin{aligned}
    \mathcal{L}_D(\varphi)
    &= \mathbb{E}_{\mathrm{exp}}\!\bigl[(D_\varphi - 1)^2\bigr]
     + \mathbb{E}_{\mathrm{pol}}\!\bigl[(D_\varphi + 1)^2\bigr] \\
    &\quad + w_{\mathrm{gp}}\,\mathbb{E}_{\mathrm{exp}}\!\bigl[
      \lVert \nabla_{(\mathbf{s}_t,\mathbf{s}_{t+1})} D_\varphi \rVert_2^2
    \bigr],
  \end{aligned}
  \label{eq:disc-loss}
\end{equation}
where $w_{\mathrm{gp}}$ weights the zero-centered gradient penalty.

\subsection{World-Model BPTT}
\label{sec:world-model-bptt}

While PPO discovers initial gaits, noisy scalar returns can limit contact and
posture precision. We therefore transfer the PPO actor weights and refine them
via BPTT over $H=32$-step imagined rollouts in Fig.~\ref{fig:method}(B). Each
rollout starts from a mixed batch of commanded and adaptive replay states. At
step $t$, the actor outputs $\mathbf{a}_t$, whereas $F_\beta$ applies the
buffered action $\mathbf{u}_t = \mathbf{a}_{t-1}$ to model the $20\text{ ms}$ control
delay and sets $\mathbf{u}_{t+1} = \mathbf{a}_t$. Predicted states update the
history $\mathbf{h}_{t+1}$, advance the gait phase, and drive differentiable
forward kinematics for foot velocities and link clearances.

To replace hard resets, we define a smooth failure probability
$\eta_t \in (0,1)$ from base-box clearance and low base height. For commanded
gaits, $\eta_t$ also incorporates an exponential moving average of
height-scaled contact-schedule errors. The shared actor minimizes the negative
survival-weighted return plus the auxiliary losses
in~\eqref{eq:est-loss}--\eqref{eq:latent-loss}~\cite{liao2026supermimic}:
\begin{align}
  &\hat{J}(\theta) = \mathbb{E}\!\left[
    \sum_{t=0}^{H-1} \gamma^t w_t \bar{r}_t^{(m)}
    + \gamma^H w_H V_\psi(\chi_H)
  \right],
  \label{eq:bptt-return}\\[2pt]
  &\mathcal{L}_\pi(\theta) = -\hat{J}(\theta)
    + \beta_{\mathrm{est}} \mathcal{L}_{\mathrm{est}}
    + \beta_{\mathrm{lat}} \mathcal{L}_{\mathrm{lat}},
  \label{eq:actor-loss}
\end{align}
where $w_0 = 1$, $w_{t+1} = w_t(1 - \eta_t)$, $\gamma$ is the discount factor,
$m \in \{\mathrm{cmd}, \mathrm{adp}\}$ indexes the locomotion mode,
$\bar{r}_t^{(m)} = r_t^{(m)} - c_{\mathrm{fail}}\eta_t$ adds the expected
failure cost with weight $c_{\mathrm{fail}}$, $\chi_H$ is the terminal critic
feature, and $\beta_{\mathrm{est}}, \beta_{\mathrm{lat}} > 0$ weight the
auxiliary losses. During this step, $F_\beta$, $D_\varphi$, and $V_\psi$ are
frozen so their input Jacobians propagate gradients through all 32 steps into
$\pi_\theta$. The critic $V_\psi$ is then updated on detached imagined
$\mathrm{TD}(\lambda)$ targets.

\subsection{Continuous Gradient Conditioning}
\label{sec:bptt-objectives}

In Fig.~\ref{fig:method}(B), CGC couples two branches in one BPTT objective layer.
It addresses vanishing gradients in clipped style dead-zones and flat terrain
cells, height--style conflict in crouches, and discontinuities at impacts and
link collisions.

\subsubsection{Style Gradient Conditioning}
For moving commanded gaits, the unclipped style reward scaled by height offset
$\delta h_t$ guides leg coordination while allowing strides beyond slow clips:
\begin{align}
  &r_{\mathrm{style},t} = \alpha_t \Bigl[1 - \frac{1}{4}\bigl(
    D_\varphi(\mathbf{s}_t, \mathbf{s}_{t+1}, \mathbf{e}_t) - 1\bigr)^2\Bigr],
  \label{eq:style-bptt}\\[2pt]
  &\alpha_t = \bigl[1 - |\delta h_t| / \Delta h_{\mathrm{fade}}\bigr]_+,
  \label{eq:style-fade}
\end{align}
where $[\cdot]_+ = \max(\cdot, 0)$ and $\Delta h_{\mathrm{fade}} = 0.10\text{ m}$.
In~\eqref{eq:style-bptt},
$\partial r_{\mathrm{style},t}/\partial D_\varphi = \tfrac{\alpha_t}{2}(1 - D_\varphi)$
stays positive for $D_\varphi < -1$ when $\alpha_t > 0$, restoring gradients in
the zero-clipped dead zone. The linear fade in~\eqref{eq:style-fade} eases
height--style gradient conflict with nominal-height TOWR clips and permits deep
knee flexion. Hip-abduction symmetry and standing posture terms preserve leg alignment.

\begin{table}[t]
  \centering
  \caption{Differentiable Contact Objectives in Imagined Rollouts}
  \label{tab:contact-rewards}
  \renewcommand{\arraystretch}{1.35}
  \begin{tabular}{@{}l@{\hspace{0.55em}}l@{}}
    \noalign{\hrule height 0.9pt}
    \rule{0pt}{3.0ex}Objective and Mode & Reward Contribution \\[2pt]
    \hline
    \noalign{\vskip 3pt}
    \rule{0pt}{3.2ex}Timing, cmd. &
    $\begin{aligned}
      -\frac{1}{4}\sum\nolimits_{i=1}^{4}\Bigl[
        &\lambda_F(1-C_i)\bigl(1 - e^{-F_i^2/\sigma_F}\bigr)\\[-1pt]
      + &\lambda_v C_i\bigl(1 - e^{-\lVert \mathbf{v}_{i,xy}\rVert_2^2/\sigma_v}\bigr)
      \Bigr]
    \end{aligned}$ \\[7pt]
    Landing, cmd. &
    $-\sum\nolimits_{i=1}^{4} [-v_{i,z}]_+ \lVert \mathbf{v}_i\rVert_2^2\, e^{-[h_i^{\mathrm{foot}}]_+/\delta}$ \\[5pt]
    Collision, both &
    $-\dfrac{\epsilon_c}{s_c}\sum\nolimits_{\ell=1}^{8}\operatorname{softplus}\!\Bigl(\dfrac{b_c - h_\ell^{\mathrm{link}}}{\epsilon_c}\Bigr)$ \\[6pt]
    \noalign{\hrule height 0.9pt}
  \end{tabular}
\end{table}

\subsubsection{Contact and Terrain Gradient Conditioning}
The gait clock advances with step frequency $f_t$ and control interval
$\Delta t$:
\begin{equation}
  \phi_{t+1} = (\phi_t + f_t \Delta t) \bmod 1, \qquad f_t > 0,
  \label{eq:gait-clock}
\end{equation}
with standing held at a fixed stance phase.

The phase $\phi_t$, leg offsets, and stance ratio give each foot a smooth
target stance probability $C_i \in [0,1]$. The timing objective in
Table~\ref{tab:contact-rewards} uses continuous learned swing forces $F_i$ and forward-kinematic (FK) stance
slip $\mathbf{v}_{i,xy}$. Differentiable FK landing penalizes downward speed
$[-v_{i,z}]_+$ and squared foot speed $\lVert\mathbf{v}_i\rVert_2^2$ at low
clearance $h_i^{\mathrm{foot}}$ to soften impacts. Collision applies the smooth
penalty $\operatorname{softplus}(u) = \ln(1 + e^u)$ to minimum geometry
clearance $h_\ell^{\mathrm{link}}$ across the eight leg links below $b_c$. The shaping constants
$\lambda_F, \lambda_v, \sigma_F, \sigma_v, \delta, \epsilon_c, s_c$ are positive.

Discrete heightfield grids yield zero horizontal gradients within terrain cells.
To guide foot placement, we use a straight-through smoothed terrain query at
horizontal coordinates $\mathbf{p}_{xy}$:
\begin{equation}
  \tilde{G}(\mathbf{p}_{xy}) = G(\mathbf{p}_{xy})
    + G_\sigma(\mathbf{p}_{xy})
    - \operatorname{sg}\bigl(G_\sigma(\mathbf{p}_{xy})\bigr),
  \label{eq:terrain-grad}
\end{equation}
where $G(\mathbf{p}_{xy})$ returns the exact cell height in the forward pass,
and $G_\sigma(\mathbf{p}_{xy})$ is a bilinearly interpolated,
Gaussian-smoothed map that provides horizontal gradients during
backpropagation.

\section{TRAINING}

\subsection{Simulation and Randomization}

We train $4{,}096$ parallel environments on one RTX 2080 Ti in Isaac
Gym~\cite{makoviychuk2021isaac,rudin2022leggedgym}. Our quadruped Qua weighs
$13.9\text{ kg}$ with $12$ actuated joints and a $24\text{ N}\cdot\text{m}$
torque limit. It runs a $50\text{ Hz}$ policy and a $200\text{ Hz}$ PD
controller under a $20\text{ ms}$ control delay. Episodes terminate early upon
base contact, collapse, or persistent contact-schedule errors in commanded
mode.

Environments split evenly between commanded and adaptive modes. Commanded
robots sample walk, trot, pace, pronk, and bound over $[1, 4]\text{ Hz}$, plus
standing, across target heights $[0.15, 0.30]\text{ m}$. Adaptive robots
traverse five terrain types at the nominal $0.30\text{ m}$ height. Style
supervision uses only $10$ flat-ground TOWR clips across the five moving gaits
at $2$ and $4\text{ Hz}$, $0.30\text{ m}$ height, and speeds near $0.30$ and
$0.65\text{ m/s}$, without standing, crouching, turning, or rough terrain.
Table~\ref{tab:domain-rand} lists the domain randomization ranges, supplemented
by observation noise and external disturbances in both simulator and imagined
rollouts.

\begin{table}[t]
  \centering
  \caption{Domain Randomization Parameters}
  \label{tab:domain-rand}
  \renewcommand{\arraystretch}{1.12}
  \begin{tabular*}{\columnwidth}{@{}l@{\extracolsep{\fill}}l@{\extracolsep{\fill}}l@{}}
    \noalign{\hrule height 0.9pt}
    \rule{0pt}{2.4ex}Parameters & Range [Min, Max] & Unit \\[1.5pt]
    \hline
    \rule{0pt}{2.4ex}Ground Friction & $[0.6, 3.0]$ & None \\
    Ground Restitution & $[0.2, 0.6]$ & None \\
    Link Mass Scale & $[0.8, 1.2]$ & None \\
    Added Base Mass & $[-1.0, 3.0]$ & kg \\
    Added Mass Position & $[-0.035, 0.035]$ & m \\
    Motor Strength & $[0.9, 1.1]$ & None \\
    Motor $K_p$ & $[0.9, 1.1]$ & None \\
    Motor $K_d$ & $[0.9, 1.1]$ & None \\
    Joint Position Offset & $[-0.15, 0.15]$ & rad \\
    External Force & $[-10.0, 10.0]$ & N \\
    Force Lever Arm & $[-0.05, 0.05]$ & m \\[2pt]
    \noalign{\hrule height 0.9pt}
  \end{tabular*}
\end{table}

\subsection{Warm-Up and BPTT Schedule}

We initialize $\pi_\theta$ from a fixed-height $0.30\text{ m}$ PPO policy with
a newly initialized critic $V_\psi$, and collect noisy simulator rollouts into
replay. Because unvisited crouched states can cause critic value misranking
when expanding a fixed-height policy to variable heights, we zero the
height-input weights of $E_{\mathrm{cmd}}$ at transfer and initialize $80\%$ of
commanded episodes at their target height via analytical sagittal inverse
kinematics for immediate replay coverage. Training runs in two stages. A
$300$-iteration warm-up first fits $F_\beta$ and $D_\varphi$ before policy
updates begin. Each subsequent iteration alternates simulator collection,
$F_\beta$ and $D_\varphi$ updates, one $32$-step BPTT actor update, and
imagined $\mathrm{TD}(\lambda)$ critic fitting. Algorithm~1 summarizes the
training loop.

To improve disturbance recovery directly through first-order gradients, $20\%$
of imagined rollouts inject a random base-velocity push and $20\%$ apply a
random external base force via $F_\beta$. Whenever policy updates start, the
actor learning rate ramps linearly over $1{,}000$ iterations so $F_\beta$ adapts
to new behaviors before large policy steps occur. If the non-gait fall rate among
the $75\%$ low-noise Gaussian environments of Section~\ref{sec:model-fitting}
exceeds $1.0$ per robot-minute over two consecutive log windows, a collapse
guard rolls $\pi_\theta$ and $V_\psi$ back to the latest snapshot and halves
the learning-rate scale while retaining $F_\beta$ so the world model keeps the
newly observed failure dynamics.

\begin{table}[t]
  \centering
  \vspace{0pt}
  \footnotesize
  \renewcommand{\arraystretch}{1.10}
  \begin{tabular*}{\columnwidth}{@{}r@{\hspace{5pt}}l@{}}
    \noalign{\hrule height 0.9pt}
    \multicolumn{2}{@{}l@{}}{\makebox[\columnwidth][l]{\rule{0pt}{2.3ex}\textbf{Algorithm 1}\hspace{0.5em}\method{} World-Model BPTT Training}} \\[1.5pt]
    \hline
    \multicolumn{2}{@{}l}{\rule{0pt}{2.2ex}\textbf{Input:} Pretrained PPO actor $\pi_\theta$; TOWR clips $\mathcal{M}$; $N_w{=}300$,} \\
    \multicolumn{2}{@{}l}{\phantom{\textbf{Input:} }$K{=}8$, $H{=}32$, $20\text{ ms}$ control delay.} \\
    \multicolumn{2}{@{}l}{\textbf{Output:} Encoders $E_{\mathrm{cmd}}$, $E_{\mathrm{adp}}$ and proprioceptive actor $\pi_\theta$.} \\[1.5pt]
    \hline
    \rule{0pt}{2.2ex}1: & Zero height-input weights of $E_{\mathrm{cmd}}$; init $F_\beta, D_\varphi, V_\psi$ \\
    2: & Init sequence replay $\mathcal{B}$ and rare-event archive $\mathcal{A}_r$ \\
    3: & Collect initial noisy rollouts into $\mathcal{B}$ \\
    4: & \textbf{for} iteration $k = 1, 2, \dots$ \textbf{do} \\
    5: & \quad Collect $2$ sim steps into $\mathcal{B}, \mathcal{A}_r$ with $80\%$ cmd. IK height resets \\
    6: & \quad \textbf{for} $n = 1$ \textbf{to} $4$ \textbf{do} \\
    7: & \quad\quad Sample $K$-step windows uniformly, by priority, and from $\mathcal{A}_r$ \\
    8: & \quad\quad Update residual world model $F_\beta$ via~\eqref{eq:world-model-loss} \\
    9: & \quad \textbf{end for} \\
    10: & \quad Update gait-conditioned $D_\varphi$ on $\mathcal{B}, \mathcal{M}$ via~\eqref{eq:disc-loss} \\
    11: & \quad \textbf{if} $k > N_w$ \textbf{then} \\
    12: & \quad\quad Freeze $F_\beta, D_\varphi, V_\psi$ and keep input Jacobians active \\
    13: & \quad\quad Seed mixed commanded/adaptive batch from $\mathcal{B}$ \\
    14: & \quad\quad Compute $\mathcal{L}_{\mathrm{est}}$~\eqref{eq:est-loss} and detached $\mathcal{L}_{\mathrm{lat}}$~\eqref{eq:latent-loss} \\
    15: & \quad\quad Unroll $H{=}32$ steps through $F_\beta$ with delay $\mathbf{u}_t{=}\mathbf{a}_{t-1}$ \\
    16: & \quad\quad Apply CGC: style~\eqref{eq:style-bptt}--\eqref{eq:style-fade}, contact in Table~\ref{tab:contact-rewards}, terrain~\eqref{eq:terrain-grad} \\
    17: & \quad\quad Update $\pi_\theta$ via BPTT and aux.\ losses~\eqref{eq:bptt-return}--\eqref{eq:actor-loss} \\
    18: & \quad\quad Fit critic $V_\psi$ on detached imagined $\mathrm{TD}(\lambda)$ targets \\
    19: & \quad \textbf{end if} \\
    20: & \textbf{end for} \\[2pt]
    \noalign{\hrule height 0.9pt}
  \end{tabular*}
\end{table}

\begin{figure*}[t]
  \centering
  \setlength{\abovecaptionskip}{4pt}
  \includegraphics[width=\textwidth]{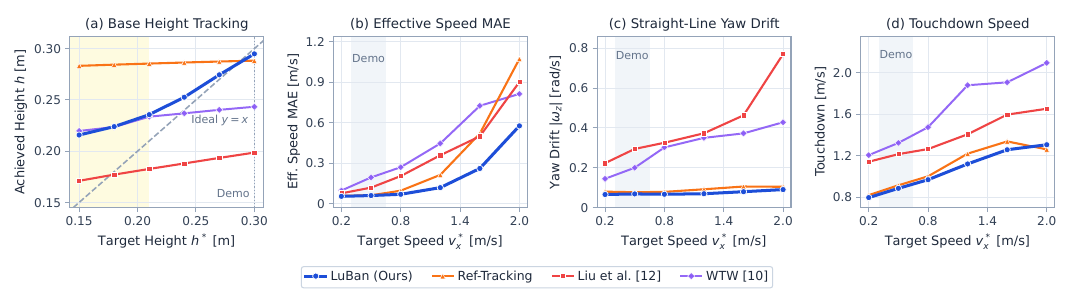}
  \caption{Commanded multi-gait extrapolation of \method{} and baselines beyond
  sparse flat-ground TOWR demonstrations at $h = 0.30\text{ m}$ and speeds near
  $0.30$ and $0.65\text{ m/s}$. (a) Mean base height in moving gaits over
  $h^* \in [0.15, 0.30]\text{ m}$, with crouch targets shaded.
  (b) Failure-penalized effective speed MAE, (c) straight-line yaw drift,
  and (d) foot touchdown speed across $v_x^* \in [0.2, 2.0]\text{ m/s}$.
  Gray bands mark demonstration speeds.}
  \label{fig:extrapolation}
\end{figure*}

Alongside CGC in Section~\mbox{\ref{sec:bptt-objectives}}, both modes optimize
velocity and base-height tracking with joint-limit, torque, and smoothness penalties.
Adaptive mode adds foot-clearance and base-damping terms on uneven terrain. All
networks are trained with Adam using learning-rate warm-up, cosine decay, and
gradient clipping. Table~\ref{tab:network-arch} summarizes the MLP
architectures for the proprioceptive policy and privileged training modules.

\begin{table}[t]
  \centering
  \caption{MLP Network Architectures}
  \label{tab:network-arch}
  \renewcommand{\arraystretch}{1.15}
  \begin{tabular*}{\columnwidth}{@{}l@{\extracolsep{\fill}}c@{\extracolsep{\fill}}c@{\extracolsep{\fill}}c@{}}
    \noalign{\hrule height 0.9pt}
    \rule{0pt}{2.4ex}Module & Inputs & Hidden Layers & Outputs \\[1.5pt]
    \hline
    \multicolumn{4}{@{}l}{\rule{0pt}{2.4ex}\textit{$50\text{ Hz}$ proprioceptive deployment}} \\[1pt]
    Memory Enc. & $\mathbf{h}_t$ & $[256, 128]$ & $\mathbf{m}_t$ \\
    Vel.\ Estimator & $\mathbf{m}_t$ & $[64, 32]$ & $\hat{\mathbf{v}}_t$ \\
    Cmd.\ Enc.\ $E_{\mathrm{cmd}}$ & $\rho_t$ & $[64, 32]$ & $\mathbf{z}_t^{\mathrm{cmd}}$ \\
    Adp.\ Gen.\ $E_{\mathrm{adp}}$ & $\mathbf{c}_t, \mathbf{p}_t$ & $[128, 64]$ & $\mathbf{z}_t^{\mathrm{adp}}$ \\
    Shared Actor $\pi_\theta$ & $\mathbf{c}_t, \mathbf{m}_t, \hat{\mathbf{v}}_t, \mathbf{z}_t$ & $[256, 128, 64]$ & $\mathbf{a}_t$ \\[2pt]
    \hline
    \multicolumn{4}{@{}l}{\rule{0pt}{2.4ex}\textit{Privileged modules used only in training}} \\[1pt]
    World Model $F_\beta$ & $\mathbf{x}_t, \mathbf{u}_t, \xi_t, \mathbf{d}_t, \mathbf{T}_t$ & $[1024, 1024, 1024]$ & $\Delta\hat{\mathbf{x}}_t, \hat{\mathbf{y}}_{t+1}$ \\
    Discriminator $D_\varphi$ & $\mathbf{s}_t, \mathbf{s}_{t+1}, \mathbf{e}_t$ & $[1024, 512]$ & $D_\varphi$ \\
    Critic $V_\psi$ & $\chi_t$ & $[256, 128]$ & $V_\psi$ \\[2pt]
    \noalign{\hrule height 0.9pt}
  \end{tabular*}
\end{table}

\subsection{Velocity and Terrain Curricula}

Each commanded gait maintains an independent velocity
grid~\cite{margolis2022rapid} with $39$ bins over $v_x \in [-2.0, 2.0]\text{ m/s}$,
$v_y \in [-0.6, 0.6]\text{ m/s}$, and
$\omega_z \in [-1.57, 1.57]\text{ rad/s}$. Sampling begins near zero velocity
for stable initial stepping. Neighboring command bins open once velocity
tracking and contact-schedule rewards consistently exceed their thresholds.

The simulation terrain forms a $10 \times 24$ grid of
$8\text{ m} \times 8\text{ m}$ triangle-mesh tiles, where rows index difficulty
levels $0$--$9$ and columns assign terrain types. Eight flat columns are
reserved for commanded gaits. The remaining $16$ columns serve adaptive robots
across five terrain families: three columns each for rough flat ground, slopes,
waves, and discrete obstacles, plus four columns for stairs. Slopes and stairs
alternate by column between uphill and downhill or ascending and descending
profiles around a $3\text{ m}$ central platform, yielding seven terrain classes.
Across Levels~\mbox{$0$--$9$}, terrain difficulty scales linearly: rough-flat
noise grows from $\pm 1.0$ to $\pm 7.3\text{ cm}$, slopes steepen up to
$19.8^\circ$, wave amplitude rises to
$13.5\text{ cm}$, discrete obstacles reach $5.0$--$15.8\text{ cm}$, and
$0.31\text{ m}$-tread stairs increase in step height from $5.0$ to $21.2\text{ cm}$.
On continuous terrains and obstacles, difficulty rises after episodes with
sufficient linear-velocity tracking and decreases otherwise. On stairs, robots
advance after traveling more than half a tile from the origin and move down if
displacement falls below half the commanded distance. Adaptive robots use a
fixed velocity range until clearing the hardest rough-flat level unlocks the
full velocity curriculum.

\section{RESULTS}

We evaluate \method{} through unified simulation benchmarks and real-world
hardware trials on Qua.

\subsection{Experimental Setup}

Qua's onboard CPU runs five TorchScript MLPs via C++ LibTorch using IMU
and joint encoder inputs. In simulation, each condition runs across $40$ parallel
environments under simulator seed~$42$, totaling $1{,}200$ speed rollouts,
$1{,}440$ height rollouts, and $2{,}800$ terrain trials per dual-mode policy,
with a nominal $20\text{ ms}$ control delay and randomization disabled. At $2\text{ Hz}$, the
five moving gaits run over $v_x^* \in \{0.2,0.5,0.8,1.2,1.6,2.0\}\text{ m/s}$.
We sweep $h^* \in \{0.15,0.18,0.21,0.24,0.27,0.30\}\text{ m}$ at
$0.5\text{ m/s}$ in motion and at rest for standing.

\begin{table*}[t]
  \centering
  \caption{Quantitative Simulation Comparison Across Commanded and Adaptive Benchmarks}
  \label{tab:sim-comparison}
  \renewcommand{\arraystretch}{1.15}
  \begin{tabular*}{\textwidth}{@{}l@{\extracolsep{\fill}}c@{\extracolsep{\fill}}c@{\extracolsep{\fill}}c@{\extracolsep{\fill}}c@{\extracolsep{\fill}}c@{\extracolsep{\fill}}c@{\extracolsep{\fill}}c@{\extracolsep{\fill}}c@{\extracolsep{\fill}}c@{}}
    \noalign{\hrule height 0.9pt}
    \rule{0pt}{2.4ex}Method & Fail. & Vel.$^*$ & Yaw & TD & Imp. & Height$^*$ & Climbing & Cos. & Score \\
    & [\%] $\downarrow$ & [m/s] $\downarrow$ & [rad/s] $\downarrow$ & [m/s] $\downarrow$ & $\downarrow$ & [cm] $\downarrow$ & [\%] $\uparrow$ & $\uparrow$ & $\uparrow$ \\[1.5pt]
    \hline
    \rule{0pt}{2.4ex}Walk These Ways~\cite{margolis2022walk} & $23.8$ & $0.424$ & $0.302$ & $1.66$ & $0.155$ & $6.14$ & -- & -- & -- \\
    PPO by Liu et al.~\cite{liu2025skill} & $0.7$ & $0.359$ & $0.408$ & $1.38$ & $0.207$ & $\underline{5.97}$ & $27.5$ & $0.38$ & $0.56$ \\
    Ref-Tracking BPTT & $\mathbf{0.0}$ & $\underline{0.336}$ & $\underline{0.090}$ & $\underline{1.09}$ & $\mathbf{0.122}$ & $6.39$ & $\underline{45.2}$ & $\mathbf{0.99}$ & $\underline{0.84}$ \\
    \textbf{\method{}} & $\underline{0.1}$ & $\mathbf{0.189}$ & $\mathbf{0.073}$ & $\mathbf{1.06}$ & $\underline{0.124}$ & $\mathbf{2.73}$ & $\mathbf{46.8}$ & $\underline{0.91}$ & $\mathbf{0.99}$ \\[2pt]
    \noalign{\hrule height 0.9pt}
  \end{tabular*}\\[3pt]
  \raggedright\footnotesize
  $^*$Failure-penalized effective MAE assigns $|v_x^*|$ to failed speed
  rollouts and $15\text{ cm}$ to failed height rollouts, eliminating
  survivorship bias. Imp.\ denotes the mean touchdown impact penalty from
  Table~\ref{tab:contact-rewards}. Height MAE averages across
  $h^* \in [0.15, 0.30]\text{ m}$ including standing where supported, and
  Climbing denotes ascending-stair success. \textit{Score} is the equal-weight
  ratio-to-best average across all eight metrics over the three dual-mode
  policies using survival $100\%-\text{Fail.}$, with worst-axis floors of
  $0.92$ for \method{}, $0.43$ for Ref-Tracking, and $0.18$ for PPO. Bold
  marks the best and underline marks the second-best.
\end{table*}

\begin{figure*}[t]
  \centering
  \setlength{\abovecaptionskip}{3.5pt}
  \includegraphics[width=\textwidth]{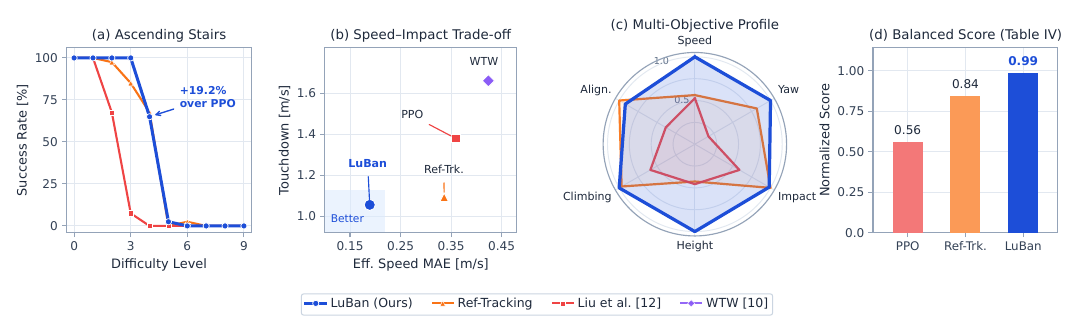}
  \caption{Adaptive terrain and multi-objective comparison. (a) First-attempt
  stair ascent over $3.5\text{ m}$ at $v_x^* = 1.0\text{ m/s}$ across Levels~$0$--$9$
  for dual-mode policies, with mean gain over PPO in percentage points.
  (b) Speed--impact trade-off, where lower left is better. (c) Ratio-to-best
  profile for speed, yaw, impact, height, climbing, and alignment. (d) Equal-weight
  \textit{Score} across the eight metrics in Table~\ref{tab:sim-comparison}.}
  \label{fig:terrain}
\end{figure*}

\begin{figure}[!t]
  \centering
  \setlength{\abovecaptionskip}{4pt}
  \includegraphics[width=\columnwidth]{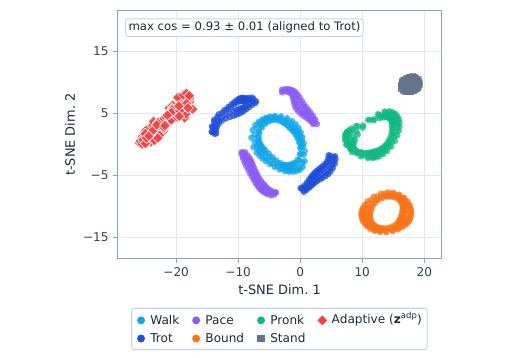}
  \caption{Cosine-metric t-SNE visualization of \method{}'s shared unit-norm
  gait latent space $\mathbb{S}^{15}$ across six commanded gait manifolds
  swept over phase and step frequency and rough-terrain adaptive rollouts
  at $v_x^* = 1.0\text{ m/s}$ across seven terrain classes. With detached
  latent alignment at $\beta_{\mathrm{lat}} = 0.3$, adaptive latents anchor
  directly onto the commanded trot manifold at $\cos = 0.93 \pm 0.01$.}
  \label{fig:latent-tsne}
\end{figure}

Adaptive trials measure first-attempt $3.5\text{ m}$ crossings at
$1.0\text{ m/s}$ over seven terrain classes at Levels~$0$--$9$.
Commanded trials run $500$ steps per condition, including $100$ warm-up steps.

\begin{itemize}
  \item \textbf{Walk These Ways~\cite{margolis2022walk}}, or WTW, trains PPO
  on Qua at $[0.16, 0.33]\text{ m}$ for trot, pace, pronk, and bound.
  \item \textbf{PPO by Liu et al.~\cite{liu2025skill}} fine-tunes the same
  fixed-height $0.30\text{ m}$ dual-mode actor with model-free PPO, matching
  \method{}'s variable-height commands, IK resets, style fade, standing gait,
  adaptive mode, and reward scales. PPO uses $491.5$M steps against
  $123.0$M for \method{}, or $4\times$ the fine-tuning budget.
  \item \textbf{Ref-Tracking BPTT} matches \method{}'s budget, PPO
  initialization, height commands, and IK resets. It replaces adversarial
  style with time-aligned joint tracking.
  \item \textbf{Ablations} separately remove CGC, style fade and IK resets,
  differentiable landing and terrain smoothing, or latent anchoring from
  the same initialization.
\end{itemize}

\subsection{Simulation Experiments}

\begin{figure}[t]
  \centering
  \setlength{\abovecaptionskip}{4pt}
  \includegraphics[width=\columnwidth]{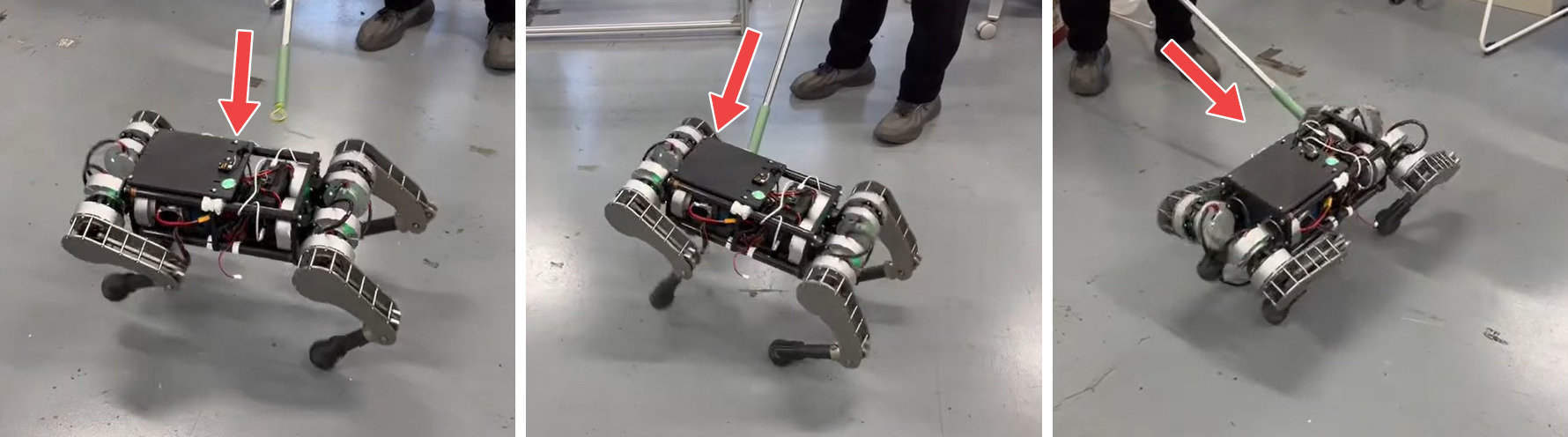}
  \caption{External push-recovery trials of \method{} on Qua across commanded gaits. From left to right, Qua recovers from lateral pole pushes during trotting, bounding, and crouched pacing; red arrows indicate push directions.}
  \label{fig:real-disturbance}
\end{figure}

\begin{figure}[t]
  \centering
  \setlength{\abovecaptionskip}{4pt}
  \includegraphics[width=\columnwidth]{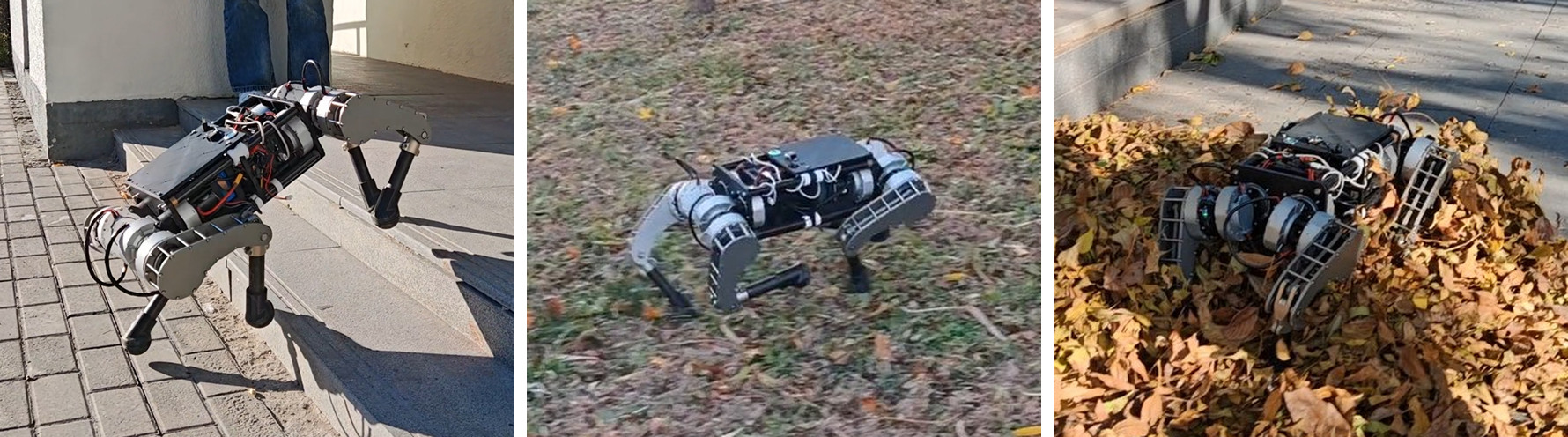}
  \caption{Adaptive locomotion of \method{} on Qua over uneven outdoor terrain.
  From left to right, Qua descends stairs, climbs a grassy slope, and
  traverses a dense pile of autumn leaves.}
  \label{fig:real-adaptive}
\end{figure}

\textit{1) Multi-Gait Speed and Impact Extrapolation.} WTW often fails in
aerial gaits, with $23.8\%$ failure overall. At $4\times$ budget, matched
PPO reduces failure to $0.7\%$ but incurs $0.359\text{ m/s}$ effective speed
error and averages $1.13\text{ m/s}$ at a $2.0\text{ m/s}$ command. Its
yaw drift reaches $0.408\text{ rad/s}$, and it lands at $1.38\text{ m/s}$
with a $0.207$ impact penalty. Matched PPO fares worse at $1\times$ budget
with $3.4\%$ failure, $0.444\text{ rad/s}$ yaw drift, and a $0.53$
\textit{Score}. Ref-Tracking avoids failures through stable contact timing,
but time-aligned joint targets limit stride extension. It averages
$0.93\text{ m/s}$ at the $2.0\text{ m/s}$ command against \method{}'s
$1.43\text{ m/s}$. With $0.1\%$ failure, \method{} cuts effective speed
error by $44\%$ relative to Ref-Tracking and $47\%$ relative to PPO, while
reducing PPO's yaw drift by $82\%$. It alone occupies the lower-left Pareto
corner in Fig.~\ref{fig:terrain}(b).

\textit{2) Crouched Posture Decoupling.} Even at $4\times$ budget with
matched height commands and IK resets, PPO collapses to
$0.171$--$0.199\text{ m}$ in motion in Fig.~\ref{fig:extrapolation}(a)
and $0.145$--$0.151\text{ m}$ in standing. At the nominal $0.30\text{ m}$
target, its height MAE reaches $10.9\text{ cm}$ across gaits. PPO averages
$0.376\text{ m/s}$
when crouching at a $0.50\text{ m/s}$ command and has $5.97\text{ cm}$ full-range
effective height error. WTW levels off at mid-crouch with $6.14\text{ cm}$
error and loses stability in deep flexion. Ref-Tracking stays near nominal
height in motion and errs by $6.39\text{ cm}$. \method{} tracks
$h^* \in [0.15, 0.30]\text{ m}$ monotonically, spanning a $7.9\text{ cm}$
achieved-height range in motion and $12.5\text{ cm}$ in standing with zero
height failures and $0.473\text{ m/s}$ mean crouched speed. Its $2.73\text{ cm}$ full-range effective
height error is the lowest in Table~\ref{tab:sim-comparison}.

\textit{3) Adaptive Terrain, Latent Structure, and Overall Balance.}
\method{} climbs stairs with $46.8\%$ success against PPO's $27.5\%$ in
Fig.~\ref{fig:terrain}(a) and Table~\ref{tab:sim-comparison}. At Level~$3$,
success reaches $100\%$ for \method{}, $85\%$ for Ref-Tracking, and $7.5\%$
for PPO. \method{} clears $89.5\%$ of discrete-obstacle trials. Detached
alignment anchors adaptive latents to commanded trot in
Fig.~\ref{fig:latent-tsne}, with mean cosine similarity
$0.91$ overall and $0.93 \pm 0.01$ on that sweep. Ref-Tracking leads on
alignment and impact and is weakest on height at $0.43$. PPO is weakest on
yaw at $0.18$. \method{} holds a $0.92$ six-axis floor in
Fig.~\ref{fig:terrain}(c) and leads with a \textit{Score} of $0.99$, compared
with $0.84$ for Ref-Tracking and $0.56$ for PPO in Fig.~\ref{fig:terrain}(d).

\begin{table}[t]
  \centering
  \caption{Ablation of CGC Components and Latent Alignment}
  \label{tab:cgc-ablation}
  \footnotesize
  \renewcommand{\arraystretch}{1.12}
  \setlength{\tabcolsep}{2pt}
  \begin{tabular*}{\columnwidth}{@{}l@{\extracolsep{\fill}}c@{\extracolsep{\fill}}c@{\extracolsep{\fill}}c@{\extracolsep{\fill}}c@{\extracolsep{\fill}}c@{\extracolsep{\fill}}c@{\extracolsep{\fill}}c@{}}
    \noalign{\hrule height 0.9pt}
    \rule{0pt}{2.3ex}Variant & Fail. & Vel.$^*$ & Yaw & TD & Imp. & Height$^*$ & Cos. \\
    & [\%] $\downarrow$ & [m/s] $\downarrow$ & [rad/s] $\downarrow$ & [m/s] $\downarrow$ & $\downarrow$ & [cm] $\downarrow$ & $\uparrow$ \\[1.5pt]
    \hline
    \rule{0pt}{2.3ex}w/o CGC & $0.6$ & $0.604$ & $0.093$ & $1.15$ & $0.241$ & $\mathbf{1.63}$ & $\mathbf{0.99}$ \\
    w/o Height Dec. & $0.3$ & $0.213$ & $0.114$ & $1.15$ & $0.128$ & $3.58$ & $\mathbf{0.99}$ \\
    w/o Contact Grad. & $0.2$ & $\mathbf{0.161}$ & $0.106$ & $1.62$ & $0.447$ & $2.69$ & $0.97$ \\
    w/o Latent Align. & $\mathbf{0.1}$ & $0.196$ & $0.090$ & $\mathbf{1.06}$ & $0.133$ & $2.86$ & $0.43$ \\
    \textbf{\method{}} & $\mathbf{0.1}$ & $0.189$ & $\mathbf{0.073}$ & $\mathbf{1.06}$ & $\mathbf{0.124}$ & $2.73$ & $0.91$ \\[2pt]
    \noalign{\hrule height 0.9pt}
  \end{tabular*}\\[2pt]
  \raggedright\footnotesize
  Metrics, $^*$, and bolding follow Table~\ref{tab:sim-comparison}.
\end{table}

\textit{4) Ablation of CGC and Latent Alignment.} In Table~\ref{tab:cgc-ablation},
w/o CGC keeps reward scales and link-collision safety but stalls above
$1.2\text{ m/s}$. Failure rises sixfold to $0.6\%$, effective speed error
more than triples to $0.604\text{ m/s}$, and impact nearly doubles to $0.241$.
It averages $0.218\text{ m/s}$ at a $2.0\text{ m/s}$ command.
In this low-speed regime, w/o CGC reaches $1.63\text{ cm}$ full-range
height MAE at $0.456\text{ m/s}$ mean forward speed on the $0.50\text{ m/s}$
height sweep against $0.482\text{ m/s}$ for \method{}. Removing only style
fade and IK resets (w/o Height Dec.) increases full-range height error by $31\%$ to
$3.58\text{ cm}$, worsens deep-crouch
moving MAE to $6.10\text{ cm}$, and raises yaw drift to $0.114\text{ rad/s}$.
Removing differentiable landing and terrain smoothing (w/o Contact Grad.) lowers speed error to
$0.161\text{ m/s}$ but raises touchdown speed by $53\%$ to $1.62\text{ m/s}$
and impact $3.6\times$ to $0.447$. Removing detached latent anchoring (w/o Latent Align.) cuts
adaptive-to-commanded cosine similarity from $0.91$ to $0.43$.

\subsection{Real-World Experiments}

\method{} transfers directly from simulation to Qua in Figs.~\ref{fig:teaser},
\ref{fig:real-disturbance}, and~\ref{fig:real-adaptive}. All trials use one
checkpoint and fixed gains as operators command velocity, gait, height, and
mode online without retuning.

\textbf{Commanded gaits and crouched postures:} Qua trots, paces, bounds,
pronks, and walks at nominal height and below $0.20\text{ m}$ in
Fig.~\ref{fig:teaser}(a)--(j). Qua coordinates leg phases and lands smoothly
without stumbling in deep flexion. In continuous outdoor runs, online gait,
standing, and height switches preserve phase and stance balance without
resets or torque spikes.

\textbf{External disturbance recovery:} In Fig.~\ref{fig:real-disturbance},
Qua recovers from abrupt indoor lateral pole pushes in trot, bound, and
crouched pace. It rapidly restores stable footholds with proprioception
alone while maintaining balance and gait rhythm.

\textbf{Adaptive uneven-terrain locomotion:} Fig.~\ref{fig:real-adaptive}
shows Qua descending stairs, climbing grassy slopes, and crossing deep
autumn leaf piles in adaptive mode using only proprioception. The
supplementary video shows the hardware trials.

\section{CONCLUSION}

We presented \method{}, a world-model BPTT framework that extends multi-gait
quadruped locomotion beyond sparse demonstrations. By combining continuous
gradient conditioning with detached latent anchoring, \method{} decouples
leg coordination from speed, frequency, and body height across
commanded and adaptive modes. Simulation benchmarks and real-world hardware trials on Qua
confirm reliable extrapolation, softer landings, and robust proprioceptive
traversal. However, several limitations remain.
Open-loop yaw drift can accumulate without heading feedback.
Moreover, blind proprioception lacks foresight on
tall obstacles and limits rough-terrain traversal mainly to adaptive trotting.
Future work will integrate onboard exteroceptive perception and heading
stabilization so diverse gaits can proactively traverse complex terrains.

\section*{ACKNOWLEDGMENT}

The authors acknowledge the use of generative AI to assist with code
generation, language refinement, and figure polishing. We also thank
Jiaxun Lu, Bo Xiong, Borui Zhai, and other members of Lab~115 for their
assistance with outdoor testing and filming.


\IEEEtriggeratref{9}

\end{document}